\documentclass{article}

\usepackage{microtype}
\usepackage{graphicx}
\usepackage{subcaption}
\usepackage{booktabs} 

\usepackage{hyperref}

\usepackage[preprint]{icml2027}

\usepackage{amsmath}
\usepackage{amssymb}
\usepackage{mathtools}
\usepackage{amsthm}

\usepackage[capitalize,noabbrev]{cleveref}

\theoremstyle{plain}

\theoremstyle{definition}

\theoremstyle{remark}

\usepackage[textsize=tiny]{todonotes}

\icmltitlerunning{Structure-Constrained Low-Rank Temporal Modeling for 4D Reconstruction}

\begin{document}

\twocolumn[
  \icmltitle{Structure-Constrained Low-Rank Temporal Modeling for Efficient 4D Reconstruction}  



  \icmlsetsymbol{equal}{*}

  \begin{icmlauthorlist}
    \icmlauthor{Guangli Hu}{ustc}
    \icmlauthor{Yayun Xiao}{ustc}
  \end{icmlauthorlist}

  \icmlaffiliation{ustc}{University of Science and Technology of China, Hefei, China}

  \icmlcorrespondingauthor{Guangli Hu}{hgl@mail.ustc.edu.cn}
  \icmlcorrespondingauthor{Yayun Xiao}{xiaoyayun661@mail.ustc.edu.cn}

  \icmlkeywords{4D Reconstruction, 3D Point Tracking, Efficient Inference}

  \vskip 0.3in
]



\printAffiliationsAndNotice{}  

\begin{abstract}
Feed-forward 4D reconstruction models infer scene geometry and motion from video in a single pass, yet evaluating trajectory fields densely across pixels and timestamps remains computationally expensive.
We present \textbf{SCLR}, a training-free, plug-and-play framework for Structure Constrained Low-Rank Temporal Reconstruction in various frozen feed-forward 4D models.
SCLR first applies \emph{Query Support Aware Exact Computation} (QSE) to evaluate the trajectory decoder only at queried pixels while preserving the dense output layout.
It then uses \emph{Chebyshev Temporal Rank Reduction} (CTR) to compute exact projected coefficients at sparse anchors using DTSH's channel-wise linearity, and reconstructs intermediate timestamps with piecewise-linear interpolation.
Finally, \emph{Geometry Preserving SE(3) Temporal Reconstruction} (GSR) interpolates anchor poses on SE(3) and maps them back to 3D point trajectories.
Experiments across multiple datasets show that SCLR reduces inference time and memory while maintaining reconstruction quality; SE(3) temporal-anchor reconstruction also transfers to other feed-forward 4D models.
Project page: \url{https://leo690201.github.io/SCLR}.

\end{abstract}

\begin{figure*}[t]
    \centering
    \includegraphics[width=0.99\textwidth]{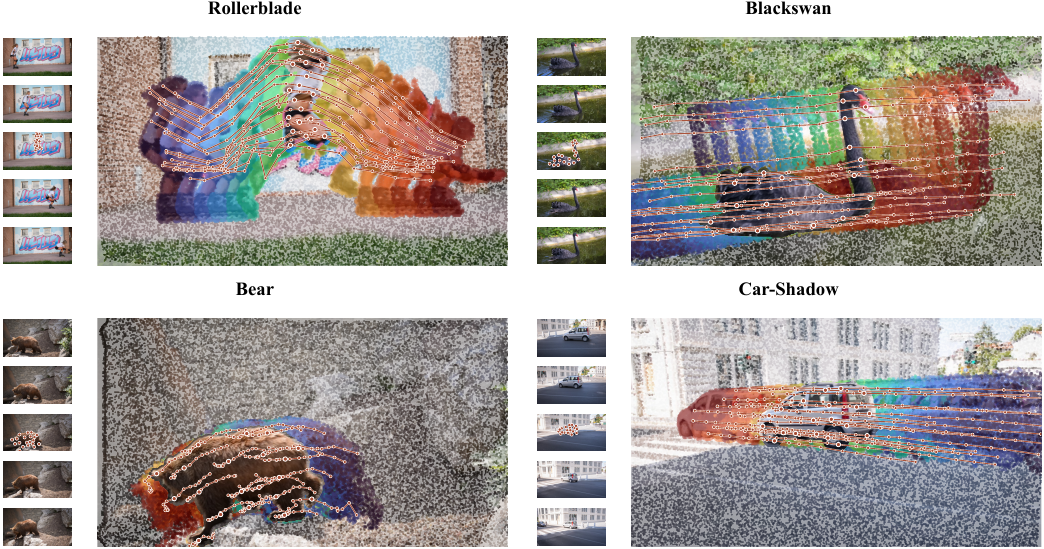}
    \caption{Temporal point-cloud motion visualizations on four DAVIS sequences, with sampled input frames at left and queried trajectories shown as red-brown curves whose markers denote temporal anchors.}
    \label{fig:teaser}
\end{figure*}

\section{Introduction}

Reconstructing dynamic 3D scenes from video requires recovering both geometry and motion over time, making 4D reconstruction a central problem in visual perception and a foundation for embodied systems, autonomous driving, and AR/VR.
Figure~\ref{fig:teaser} visualizes the queried 3D trajectories and their temporal anchors across four DAVIS sequences.
Feed-forward 3D models such as DUSt3R and VGGT infer scene geometry in a single pass~\citep{wang2024dust3r,wang2025vggt}.
For dynamic scenes, existing systems either pair a geometry model with a separate point tracker, as in VGGT with CoTracker3, or use a unified feed-forward model such as D4RT, 4RC, or OmniX~\citep{karaev2025cotracker3,zhang2026d4rt,luo2026fourc}.
D4RT and 4RC expose on-demand spatiotemporal queries, whereas OmniX predicts trajectories for every pixel and timestamp in its dense output mode.

OmniX represents the dense prediction route and is the focus of this work: its \emph{Sparse Spatiotemporal Attention} (SSA) selects dynamic tokens, while its \emph{Deformable Trajectory Sampling Head} (DTSH) combines neighboring transformation bases with learned offsets and weights to produce dense 3D point trajectories~\citep{jiang2026omnix}.
This design evaluates trajectories over the full image grid and all timestamps, even for sparse queries, leading to spatial work outside the query set and temporal coefficients computed at every timestamp.
Token Merging, FastVGGT, and LiteVGGT reduce visual transformer computation by merging or pruning tokens, but leave the trajectory field after encoding untouched~\citep{bolya2023tome,shen2025fastvggt,shu2025litevggt}.

These observations suggest a different target: reduce computation at the trajectory field, where spatial queries and temporal motion already have exploitable structure.
Our analysis identifies two properties that make this reduction possible: the trajectory decoder is separable across query rows, and DTSH applies scalar sampling weights uniformly across value channels.
Together, these properties expose complementary opportunities to reduce redundancy across the spatial and temporal axes.
This motivates a central question: \emph{Can we exploit sparse spatial queries and a low-rank temporal representation of motion to reduce redundant computation in dense trajectory fields?}
However, reducing this computation requires solving three technical challenges: (1) restricting decoder execution to the query support while preserving each queried trajectory exactly and restoring the dense output layout; (2) establishing that temporal projection commutes with DTSH's deformable sampling operator, whose offsets and weights vary by query, by exploiting its channel-wise linearity; and (3) reconstructing valid SE(3) motion from sparse anchors while enforcing normalization in the exact source frame associated with every query.

To address these challenges, we present \textbf{SCLR} (Structure Constrained Low-Rank Temporal Reconstruction).
SCLR is a training-free, plug-and-play framework for accelerating various frozen feed-forward 4D models without modifying their weights.
First, \emph{Query Support Aware Exact Computation} (QSE) restricts trajectory decoding to requested pixels and scatters the computed trajectories into the dense output layout, preserving each queried prediction exactly.
Second, \emph{Chebyshev Temporal Rank Reduction} (CTR) uses DTSH's channel-wise linearity to compute exact projections at sparse anchors and interpolates intermediate timestamps piecewise-linearly.
Finally, \emph{Geometry Preserving SE(3) Temporal Reconstruction} (GSR) decodes anchor motion as poses, interpolates them with constant body velocity on SE(3)~\citep{sola2018microlie}, and maps them back to 3D trajectories using each query's exact reference frame.

On an NVIDIA A100 GPU, SCLR accelerates OmniX inference while reducing peak memory.
Across the DriveTrack, PStudio, and ADT subsets of TAPVid-3D, SCLR reduces inference time and peak memory while maintaining tracking quality; we also evaluate temporal-anchor reconstruction on 4RC and Any4D under their model-specific protocols~\citep{koppula2024tapvid3d,luo2026fourc,karhade2025any4d}.

Our contributions are threefold:
\begin{itemize}
    \item We present SCLR as a training-free, plug-and-play framework for accelerating various frozen feed-forward 4D models without changing their pretrained weights.
    \item We introduce QSE and CTR to exploit query row separability and DTSH's channel-wise linearity, enabling exact spatial pruning and temporal rank reduction at selected anchors.
    \item We develop GSR to interpolate sparse anchor poses on SE(3) while preserving each query's reference frame, and evaluate the reconstruction across OmniX, 4RC, and Any4D.
\end{itemize}


\section{Related Work}

\noindent\textbf{Point Tracking.}
Optical flow estimates dense frame-to-frame motion, while RAFT uses recurrent all-pairs field transforms to update flow~\citep{teed2020raft}.
Long-range 2D trackers follow selected points throughout a video: PIPs propagates trajectories through occlusion, TAPIR combines per-frame initialization with temporal refinement, and CoTracker jointly updates multiple tracks~\citep{pips,tapir,karaev2023cotracker,karaev2025cotracker3}.
TAP-Vid and TAPVid-3D provide benchmarks for evaluating 2D and 3D point tracks, respectively~\citep{tapvid,koppula2024tapvid3d}.
3D trackers connect image correspondences to scene geometry: SpatialTracker lifts points into 3D, SpatialTrackerV2 models camera motion, DELTA targets dense long-range tracks, TAPIP3D uses persistent 3D geometry, and Track4World predicts world-centric tracks~\citep{xiao2024spatialtracker,xiao2025spatialtrackerv2,ngo2025delta,zhang2025tapip3d,lu2026track4world}.
These methods characterize motion through point correspondences, complementing 4D models that jointly represent geometry and temporal change.

\noindent\textbf{Feed-forward 3D Reconstruction.}
Classical structure-from-motion (SfM) and multi-view stereo (MVS) recover camera poses and geometry through multi-stage matching and optimization~\citep{schoenberger2016sfm,schoenberger2016mvs}.
Feed-forward models predict these outputs directly: DUSt3R regresses dense point maps from images without camera poses, while VGGT jointly predicts poses, depth, and point maps across views~\citep{wang2024dust3r,wang2025vggt}.
Other point-map methods broaden this design: MASt3R adds 3D-aware image matching, Spann3R uses spatial memory for sequential reconstruction, and Fast3R and MUSt3R scale prediction to many views~\citep{leroy2024mast3r,wang2025spann3r,yang2025fast3r,cabon2025must3r}.
Further extensions include dynamic-scene geometry in MonST3R, persistent state in CUT3R, permutation-equivariant geometry in Pi3, and arbitrary-view reconstruction in Depth Anything 3~\citep{zhang2025monst3r,wang2025cut3r,wang2025pi3,lin2025depthanything3}.
GeoWeaver targets long-sequence reconstruction by combining geometric priors with hierarchical test-time adaptation~\citep{jiang2026geoweaver}.
These models output per-frame depth or point maps; tracking and 4D models address temporal correspondence.

\noindent\textbf{4D Reconstruction.}
Optimization-based methods fit motion per video: OmniMotion optimizes a canonical scene, Shape of Motion and GaussTrace use compact SE(3) bases, and MoSca and GFlow use structured motion representations~\citep{wang2023omnimotion,som,hu2026gausstracepersistent3dtrajectories,lei2024mosca,wang2025gflow}.
Frame-to-frame feed-forward methods predict per-frame geometry or motion from video, without arbitrary point-time query decoding.
VGGT4D mines motion cues in pretrained VGGT attention to improve camera and frame geometry; PAGE-4D adds dynamics-aware aggregation for pose, depth, point maps, and tracking~\citep{hu2026vggt4d,zhou2026page4d}.
DynamicVGGT predicts current and future dynamic point maps in a shared reference frame~\citep{he2026dynamicvggt}.
Together, these models return frame-indexed estimates or future-frame point maps, rather than arbitrary point-time queries.
Other feed-forward formulations use paired or reference views: St4RTrack predicts point maps and correspondences for view pairs, Dynamic Point Maps and V-DPM represent changing geometry over time, and Any4D predicts metric 4D geometry from a reference view~\citep{feng2025st4rtrack,sucar2025dpm,sucar2026vdpm,karhade2025any4d}.
Query-based models expose requested points and times: D4RT decodes a queried point's 3D position at a target time from a global video representation, while 4RC supports conditional queries at arbitrary spatiotemporal locations~\citep{zhang2026d4rt,luo2026fourc}.
UniQuery4R likewise encodes a clip once, then conditions decoding on a source pixel and source-target frame pair to predict target correspondence, 3D position, and scene flow~\citep{chen2026uniquery4r}.
Dense trajectory models produce trajectories over space and time: Trace Anything uses Bézier curves for continuous paths, while OmniX expands sparse dynamic tokens into trajectories over image pixels and timestamps~\citep{liu2025traceanything,jiang2026omnix}.
These output formats determine whether computation follows input frames, requested point-time pairs, or a dense spatiotemporal field.
SCLR targets this dense output path in OmniX, where the requested spatial support and temporal evaluations expose distinct sources of redundant decoder computation.

\noindent\textbf{Efficient Visual Inference.}
Token reduction lowers the cost of visual transformers: ToMe merges similar tokens, FastVGGT prunes redundant tokens in VGGT's global attention, LiteVGGT reuses geometry-aware merge decisions, and HTTM merges tokens across attention heads and video frames~\citep{bolya2023tome,shen2025fastvggt,shu2025litevggt,wang2026httm}.
These methods accelerate visual encoding, whereas SCLR reduces the spatial and temporal computation of the trajectory decoder that consumes the encoded features.

\section{Preliminaries}
\subsection{OmniX}

OmniX is a feed-forward 4D reconstruction model comprising a
transformer backbone, a dense prediction transformer (DPT) head
for 3D geometry, and a trajectory module for dense 3D point
trajectories~\citep{jiang2026omnix}.
Its input consists of video observations of the same dynamic
scene, where $\mathbf{I}^{(i)}_j$ denotes the $j$-th frame of
video $i$.

For each frame, OmniX predicts a depth map
$\mathbf{D}^{(i)}_j$ and a camera ray map.
At pixel $\mathbf{p}=(u,v)$, let
$\mathbf{t}^{(i)}_j\in\mathbb{R}^3$ and
$\mathbf{d}^{(i)}_j(\mathbf{p})\in\mathbb{R}^3$
denote the ray origin and direction in world coordinates,
respectively.
The corresponding 3D point is
\begin{equation}
    \mathbf{P}^{(i)}_j(\mathbf{p})
    =
    \mathbf{t}^{(i)}_j
    +
    \mathbf{D}^{(i)}_j(\mathbf{p})
    \mathbf{d}^{(i)}_j(\mathbf{p}).
\end{equation}

Fix a reference frame $(i_0,j_0)$ and a reference pixel
$\mathbf{p}_0$, with reference point
$\mathbf{P}_{\mathrm{ref}}
:=\mathbf{P}^{(i_0)}_{j_0}(\mathbf{p}_0)$.
For each target frame $(i,j)$, OmniX predicts a point-dependent
rotation matrix
$\mathbf{A}^{(i)}_j(\mathbf{p}_0)\in\mathbb{R}^{3\times3}$
and translation vector
$\mathbf{b}^{(i)}_j(\mathbf{p}_0)\in\mathbb{R}^3$.
The transformed position of the reference point is
\begin{equation}
    \mathbf{X}^{(i)}_j(\mathbf{p}_0)
    =
    \mathbf{A}^{(i)}_j(\mathbf{p}_0)
    \mathbf{P}_{\mathrm{ref}}
    +
    \mathbf{b}^{(i)}_j(\mathbf{p}_0),
\end{equation}
where $\mathbf{X}^{(i)}_j(\mathbf{p}_0)$ denotes its position
at the target timestamp in the shared world coordinate system.

For the reference frame, the trajectory field
$\mathbf{T}^{(i_0)}_{j_0}$ contains $K$ trajectory
transformation bases
$\{\boldsymbol{\tau}^{(i_0)}_{j_0,k}\}_{k=1}^{K}$.
Each basis represents motion across the target timestamps
using a 9D parameterization per timestamp:
six rotation parameters and three translation parameters.
The per-pixel motion representation
$\boldsymbol{\tau}(\mathbf{p}_0)$ is obtained by
\begin{equation}
    \boldsymbol{\tau}(\mathbf{p}_0)
    =
    \sum_{k=1}^{K}
    w_k(\mathbf{p}_0)
    \boldsymbol{\tau}^{(i_0)}_{j_0,k},
\end{equation}
where $w_k(\mathbf{p}_0)$ is the predicted combination weight
for the $k$-th basis at the reference pixel.
The aggregated motion parameters are decoded into the
rotation matrices and translation vectors used above.

The trajectory module consists of Sparse Spatiotemporal
Attention (SSA) and a Deformable Trajectory Sampling Head
(DTSH).
SSA selects dynamic tokens, expands them across target
timestamps as trajectory queries, and uses spatiotemporal
cross-attention over the image tokens to predict the bases.
These bases are scattered back to their spatial token
locations to form sparse trajectory fields.
DTSH predicts pixel-dependent sampling offsets and weights
and performs multi-scale bilinear sampling and weighted
aggregation to obtain pixel-level motion parameters.
The final trajectory prediction additionally uses a
predicted dynamic score to blend the transformed trajectory
with the static reference position.

\section{Method}
\label{sec:method}

\begin{figure*}[t]
    \centering
    \includegraphics[width=0.98\textwidth]{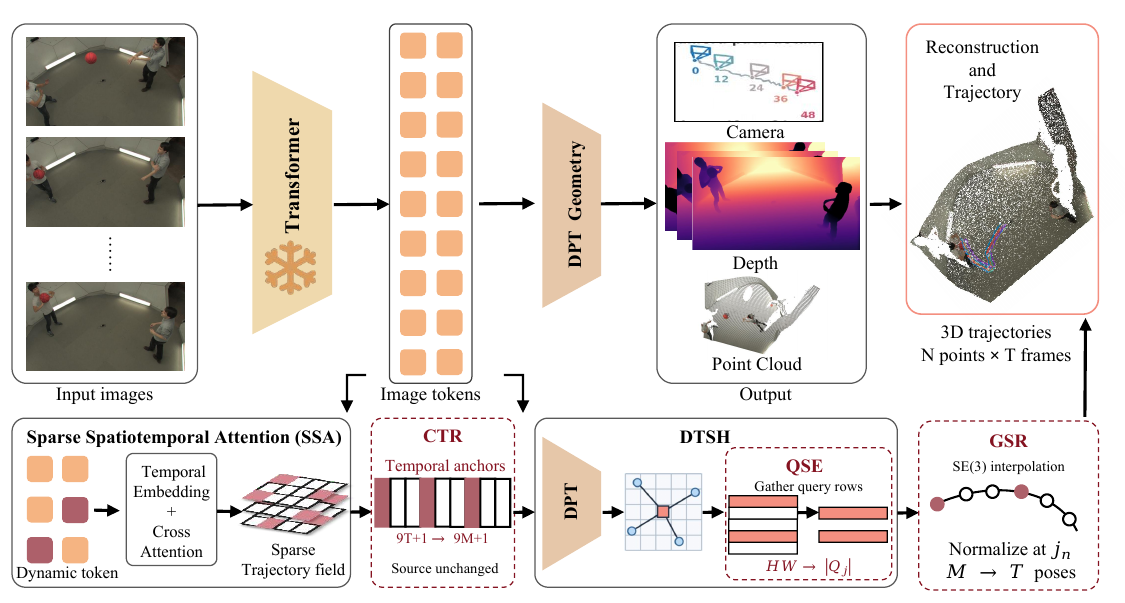}
    \caption{Overview of SCLR. QSE restricts trajectory decoding to queried pixels, CTR computes temporal coefficients at Chebyshev anchors, and GSR interpolates the resulting poses on $\mathrm{SE}(3)$ to reconstruct full trajectories.}
    \label{fig:sclr-pipeline}
\end{figure*}

SCLR is a training-free, plug-and-play framework for accelerating frozen feed-forward 4D models by reducing the spatial and temporal computation in their trajectory modules.
It retains the original image features and learned weights while making trajectory inference more efficient.
\emph{Query Support Aware Exact Computation} (QSE) restricts trajectory readout to requested source pixels, while \emph{Chebyshev Temporal Rank Reduction} (CTR) evaluates motion coefficients at a small set of temporal anchors and reconstructs intermediate frames.
\emph{Geometry Preserving SE(3) Temporal Reconstruction} (GSR) interpolates the resulting rigid poses on $\mathrm{SE}(3)$ and preserves the reference frame associated with each query.
The overall SCLR pipeline is illustrated in \cref{fig:sclr-pipeline}.

\subsection{Problem Formulation}
\label{sec:problem}

Consider an input video $\mathcal{I}=\{\mathbf{I}_j\}_{j=0}^{T-1}$ with $T$ frames of height $H$ and width $W$, and let $\Omega=\{1,\ldots,H\}\times\{1,\ldots,W\}$ denote its pixel grid.
We specify $N$ point queries as $\mathcal{Q}=\{(j_n,\mathbf{p}_n)\}_{n=1}^{N}$, where $j_n\in\{0,\ldots,T-1\}$ is a source-frame index and $\mathbf{p}_n\in\Omega$ is its pixel location.
Using the predicted depth and camera ray, query $n$ corresponds to the reference point $\mathbf{P}^{\mathrm{ref}}_n:=\mathbf{P}_{j_n}(\mathbf{p}_n)$.

Let $\theta$ denote the frozen parameters of OmniX, and let $\mathbf{P}^{\mathrm{OmniX}}_{n,j}\in\mathbb{R}^3$ denote the predicted 3D position of query $n$ at target frame $j$.
The original inference and its accelerated counterpart are thus mappings from the video and query set to trajectories over all target frames:
\begin{equation}
    \begin{aligned}
        \mathcal{P}^{\mathrm{OmniX}}_\theta
        &=F_\theta(\mathcal{I},\mathcal{Q})
        =\{\mathbf{P}^{\mathrm{OmniX}}_{n,j}\}_{n=1,\,j=0}^{N,\,T-1},\\
        \mathcal{P}^{\mathrm{SCLR}}_\theta
        &=F^{\mathrm{SCLR}}_\theta(\mathcal{I},\mathcal{Q})
        =\{\mathbf{P}^{\mathrm{out}}_{n,j}\}_{n=1,\,j=0}^{N,\,T-1}.
    \end{aligned}
\end{equation}
Here, $F_\theta$ denotes the original frozen model, $F^{\mathrm{SCLR}}_\theta$ its accelerated inference, and $\mathbf{P}^{\mathrm{out}}_{n,j}$ the trajectory position produced by SCLR.
Our goal is to reduce the computation required to produce these query trajectories while retaining the frozen model and its output representation.

\subsection{Query Support Aware Exact Computation}
\label{sec:qse}

For source frame $j$, let $\mathcal{Q}_j=\{\mathbf{p}_n\mid j_n=j\}$ denote its requested pixels, $\mathbf{T}_j$ the sparse trajectory field, and $\mathbf{U}_j$ the sampling parameters predicted by DTSH at each pixel, including its offsets, weights, and native dynamic score.
Write $\Phi(\mathbf{U}_j;\mathbf{T}_j)$ for the dense trajectory readout, and let $\Pi_{\mathcal{Q}_j}$ select rows indexed by $\mathcal{Q}_j$.
Because DTSH processes each output pixel independently once the shared field and sampling parameters are fixed, row selection commutes with trajectory evaluation:
\begin{equation}
    \Pi_{\mathcal{Q}_j}\Phi(\mathbf{U}_j;\mathbf{T}_j)
    =
    \Phi(\Pi_{\mathcal{Q}_j}\mathbf{U}_j;\mathbf{T}_j).
\end{equation}
Thus, Our Query Support Aware Exact Computation (QSE) gathers the requested rows of $\mathbf{U}_j$, evaluates DTSH on those rows, and places the resulting trajectories at the corresponding entries of the standard output layout.
Values at unrequested pixels need not be evaluated, while every requested trajectory remains the same as in the dense readout.
This reduction changes the spatial work of the trajectory readout from scaling with $HW$ to scaling with $|\mathcal{Q}_j|$; the shared feature extraction and trajectory field remain intact.

\subsection{Chebyshev Temporal Rank Reduction}
\label{sec:ctr}

Let $\mathcal{G}$ be the spatial grid of the trajectory field, and denote the trajectory transformation at location $\mathbf{x}\in\mathcal{G}$ by $\boldsymbol{\tau}(\mathbf{x})\in\mathbb{R}^{T\times 9}$, whose row $\boldsymbol{\tau}_j(\mathbf{x})\in\mathbb{R}^{9}$ contains six rotation and three translation values at target frame $j$.
The model's dynamic score is a separate scalar and is retained unchanged, reducing the value width from $9T+1$ to $9M+1$ when $M$ temporal anchors are used.

\paragraph{Anchor placement.}
We place the temporal anchors by a Chebyshev min--max criterion that minimizes the largest gap.
For an ordered anchor set $\mathcal{S}=\{a_m\}_{m=0}^{M-1}$ with both endpoints included, define $h(\mathcal{S})=\max_{0\leq m<M-1}(a_{m+1}-a_m)$ and solve
\begin{equation}
    \mathcal{S}^{\star}
    =
    \arg\min_{\substack{\mathcal{S}\subseteq\{0,\ldots,T-1\}\\
                          |\mathcal{S}|=M,\;\{0,T-1\}\subseteq\mathcal{S}}}
    h(\mathcal{S}).
\end{equation}
For a twice-differentiable temporal extension of the coefficient field, let $L_{\tau}=\max_{\mathbf{x}\in\mathcal{G},\,t\in[0,T-1]}\|\partial_t^2\boldsymbol{\tau}(\mathbf{x},t)\|_2$; linear interpolation then bounds the worst residual by $L_{\tau}h(\mathcal{S})^2/8$.
The $M-1$ gaps sum to $T-1$, so minimizing their maximum yields an evenly spaced grid up to integer rounding:
\begin{equation}
    a_m
    =
    \operatorname{round}\!\left(m\frac{T-1}{M-1}\right),
    \qquad m=0,\ldots,M-1.
\end{equation}

\paragraph{Temporal interpolation.}
Let $\mathbf{E}\in\mathbb{R}^{M\times T}$ be the selection matrix with $E_{m,j}=1$ when $j=a_m$ and zero otherwise.
The sampled coefficients are $\mathbf{Y}(\mathbf{x})=\mathbf{E}\boldsymbol{\tau}(\mathbf{x})$.
For a target frame $j$ between adjacent anchors $a_m$ and $a_{m+1}$, define $\alpha_j=(j-a_m)/(a_{m+1}-a_m)$ and reconstruct
\begin{equation}
    \widehat{\boldsymbol{\tau}}_j(\mathbf{x})
    =
    (1-\alpha_j)\mathbf{Y}(\mathbf{x})_m
    +
    \alpha_j\mathbf{Y}(\mathbf{x})_{m+1}.
\end{equation}
This piecewise-linear rule defines an interpolation matrix $\mathbf{B}\in\mathbb{R}^{T\times M}$ and gives $\widehat{\boldsymbol{\tau}}(\mathbf{x})=\mathbf{B}\mathbf{Y}(\mathbf{x})$.

\paragraph{Channel separability.}
OmniX's offset head uses Multi-Scale Deformable Attention (MSDA), whose sampler forms a scalar weighted sum of bilinear samples independently for each value channel~\citep{zhu2021deformabledetr}.
With the predicted offsets and weights held fixed, we denote this spatial sampling operator by $\mathcal{A}_{\mathrm{sp}}$.
The operator acts over the spatial grid separately for each time index and value channel.
Since $\mathcal{A}_{\mathrm{sp}}$ does not mix value channels, temporal selection commutes with spatial sampling:
\begin{equation}
    \begin{aligned}
        \mathcal{A}_{\mathrm{sp}}(\mathbf{E}\boldsymbol{\tau})
        &=
        \mathbf{E}\mathcal{A}_{\mathrm{sp}}(\boldsymbol{\tau}),\\
        \widehat{\boldsymbol{\tau}}
        &=
        \mathbf{B}\mathcal{A}_{\mathrm{sp}}(\mathbf{E}\boldsymbol{\tau})
        =
        \mathbf{B}\mathbf{E}\mathcal{A}_{\mathrm{sp}}(\boldsymbol{\tau}).
    \end{aligned}
\end{equation}
The equality is exact at the selected anchors; the approximation enters only when $\mathbf{B}$ reconstructs intermediate frames from those anchors.

\paragraph{Frequency response.}
For uniformly spaced anchors, the piecewise-linear interpolation filter has the following approximate frequency response:
\begin{equation}
    \begin{aligned}
        |\eta_k|
        &\approx
        \operatorname{sinc}^{2}\!\left(
        \frac{\pi k\bar{h}}{T}\right),
        \qquad
        \bar{h}=\frac{T-1}{M-1}.
    \end{aligned}
\end{equation}
Here $k$ is the temporal frequency index, $\eta_k$ is its response, and $\operatorname{sinc}(x)=\sin(x)/x$ with $\operatorname{sinc}(0)=1$.
Its first zero lies at a frequency index on the order of the anchor budget, so the filter retains smooth temporal variation while attenuating faster motion.
We set the anchor budget according to the measured quality and computational cost.

\subsection{Geometry Preserving SE(3) Temporal Reconstruction}
\label{sec:gsr}

\paragraph{Pose representation.}
For each query $n$ and target frame $j$, CTR provides a 9D motion coefficient consisting of a 6D rotation representation and a 3D translation.
Following OmniX, we decode the rotation representation as $\mathbf{A}_{n,j}\in\mathrm{SO}(3)$ and combine it with translation $\mathbf{b}_{n,j}\in\mathbb{R}^3$ to form the rigid pose $\mathbf{G}_{n,j}=(\mathbf{A}_{n,j},\mathbf{b}_{n,j})\in\mathrm{SE}(3)$~\citep{jiang2026omnix}.
The decoded poses form a motion field over the queried points and timestamps.

\paragraph{Interpolation on the Lie group.}
Directly interpolating the entries of a rotation matrix can produce a matrix outside $\mathrm{SO}(3)$ because the rotation group is nonlinear.
We instead express the relative motion between adjacent anchor poses in the Lie algebra $\mathfrak{se}(3)$.
For adjacent anchors $a_m$ and $a_{m+1}$, we form their relative pose and map it to the Lie algebra with the logarithm:
\begin{equation}
    \begin{aligned}
        \Delta\mathbf{G}_{n,m}
        &=
        \mathbf{G}_{n,a_m}^{-1}\mathbf{G}_{n,a_{m+1}},\\
        \boldsymbol{\Xi}_{n,m}
        &=
        \log(\Delta\mathbf{G}_{n,m})
        \in\mathfrak{se}(3).
    \end{aligned}
\end{equation}
Using the interpolation weight $\alpha_j$ from CTR, GSR scales this relative motion and maps it back to $\mathrm{SE}(3)$ with the exponential:
\begin{equation}
    \widehat{\mathbf{G}}_{n,j}
    =
    \mathbf{G}_{n,a_m}
    \exp(\alpha_j\boldsymbol{\Xi}_{n,m}),
    \qquad
    a_m\leq j\leq a_{m+1}.
\end{equation}
This interpolation assumes a constant body twist between anchors and keeps each reconstructed rotation in $\mathrm{SO}(3)$~\citep{sola2018microlie}.

\paragraph{Reference frame normalization.}
OmniX expresses each query trajectory relative to its source frame.
When the source timestamp $j_n$ is not an anchor, GSR first evaluates its pose using the same interpolation, then applies OmniX's normalization relative to that source frame.
Let $\overline{\mathbf{A}}_{n,j}$ and $\overline{\mathbf{b}}_{n,j}$ denote the normalized rotation and translation.
For the source point $\mathbf{P}^{\mathrm{ref}}_n$, OmniX's native binary gate $g_n$, computed from its predicted dynamic score, blends the transformed point with the static point:
\begin{equation}
    \begin{aligned}
        \mathbf{P}^{\mathrm{ref}}_n
        &=
        \mathbf{P}_{j_n}(\mathbf{p}_n),\\
        \mathbf{P}^{\mathrm{out}}_{n,j}
        &=
        g_n\left(
            \overline{\mathbf{A}}_{n,j}\mathbf{P}^{\mathrm{ref}}_n
            +\overline{\mathbf{b}}_{n,j}
        \right)
        +(1-g_n)\mathbf{P}^{\mathrm{ref}}_n.
    \end{aligned}
\end{equation}
At the source frame, normalization gives the identity transform and recovers the source point exactly.

\section{Experiments}

\begin{figure}[t]
    \centering
    \includegraphics[width=\columnwidth]{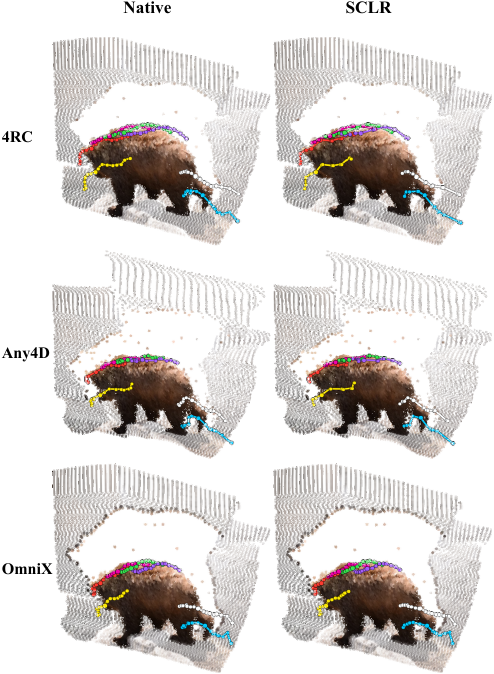}
    \caption{Reconstructed 3D scenes and bear trajectories on the DAVIS bear sequence. Rows show 4RC, Any4D, and OmniX; columns show native inference and SCLR. All models use the same seven query locations on the moving bear, and each row shares scene geometry, view, and crop across columns.}
    \label{fig:trajectory-comparison}
\end{figure}

\begin{table*}[t]
\caption{TAPVid-3D tracking quality and end-to-end efficiency: quality is scored on each dataset's official 50-video minival subset at 48 frames with at most 32 queries per video; timing uses fixed 48-frame inputs with 154, 48, and 32 queries for DriveTrack, PStudio, and ADT, respectively; each metric has separate dense OmniX and SCLR subcolumns, and speedup is their latency ratio.}
\label{tab:main-results}
\centering
\scriptsize
\begin{tabular*}{\textwidth}{@{\extracolsep{\fill}}lccccccccc@{}}
\toprule
\textbf{Dataset} & \multicolumn{2}{c}{\textbf{APD$_{3D}$} $\uparrow$} & \multicolumn{2}{c}{\textbf{3D-AJ} $\uparrow$} & \multicolumn{2}{c}{\textbf{Latency (ms)}} & \multicolumn{2}{c}{\textbf{Peak memory (GB)}} & \textbf{Speedup} \\
\cmidrule(lr){2-3}\cmidrule(lr){4-5}\cmidrule(lr){6-7}\cmidrule(lr){8-9}
 & \textbf{OmniX} & \textbf{SCLR} & \textbf{OmniX} & \textbf{SCLR} & \textbf{OmniX} & \textbf{SCLR} & \textbf{OmniX} & \textbf{SCLR} & \\
\midrule
DriveTrack & $0.18230$ & $0.18220$ & $0.10880$ & $0.10870$ & $13{,}592.8$ & $2{,}217.1$ & $60.41$ & $30.30$ & $6.13\times$ \\
PStudio & $0.11461$ & $0.11411$ & $0.07113$ & $0.07093$ & $13{,}452.2$ & $2{,}197.5$ & $60.41$ & $30.29$ & $6.12\times$ \\
ADT & $0.35680$ & $0.35680$ & $0.24910$ & $0.24910$ & $13{,}318.7$ & $2{,}177.3$ & $60.41$ & $30.29$ & $6.12\times$ \\
\bottomrule
\end{tabular*}
\end{table*}

\subsection{Experimental Setup}

\paragraph{Implementation details.}
We use the frozen OmniX model and apply SCLR only during inference, without changing its pretrained weights~\citep{jiang2026omnix}.
All experiments run on a single NVIDIA A100-SXM4 GPU with 80~GB memory; input frames are resized and cropped to $280\times504$ pixels.
The main OmniX setting uses 48 consecutive frames and 12 temporal anchors placed by the Chebyshev min--max solution, with spatiotemporal rank 16, offset frame rank 24, and memory stride 64.
We use bfloat16 inference for the spatiotemporal module and offset head, and reconstruct trajectories in blocks of eight source frames to limit peak memory.
For end-to-end profiling, we measure one fixed 48-frame clip per dataset for three timed repeats; the clips contain 154, 48, and 32 queries for DriveTrack, PStudio, and ADT, respectively.
For each dataset, the dense and accelerated paths use the same clip and GPU.
To study how acceleration scales with input length, we fix the query count at 64 and measure inputs of 16, 24, 32, 48, and 64 frames on DriveTrack as a representative dataset.
We use linear temporal interpolation and hold the remaining acceleration settings constant.

\paragraph{Datasets and evaluation protocol.}
We evaluate 3D point tracking on the DriveTrack, Panoptic Studio (PStudio), and Aria Digital Twin (ADT) subsets of TAPVid-3D~\citep{koppula2024tapvid3d}.
For the main quality results, we use the official TAPVid-3D minival split, which contains 50 videos from each source.
We take the benchmark's annotated query locations, timestamps, and visibility labels, and evaluate 48 consecutive input frames per video.
We retain at most 32 valid annotated queries per input, selecting them at evenly spaced positions in the ordered query list when more are available.
Query timestamps may fall anywhere within the input window.
For the input-length quality analysis, we also evaluate 24- and 32-frame inputs on the same DriveTrack validation subset.

\paragraph{Evaluation metrics.}
We follow the official TAPVid-3D dataset protocol, apply global median rescaling, and report APD$_{3D}$ and 3D Average Jaccard (3D-AJ)~\citep{koppula2024tapvid3d}.
For each video, we scale predicted 3D tracks by the median ratio of ground-truth to predicted point norms over visible observations before scoring.
For a pixel threshold $\delta_{2D}\in\{1,2,4,8,16\}$, TAPVid-3D back-projects it to the depth-adaptive 3D threshold $\delta_{3D}=Z_{\mathrm{gt}}\delta_{2D}/f$, where $Z_{\mathrm{gt}}$ is the ground-truth depth and $f$ is the camera focal length.
APD$_{3D}$ is the mean fraction of ground-truth-visible observations whose Euclidean 3D error falls below each of the five thresholds; it does not use predicted visibility.
3D-AJ is the mean Jaccard score over the same thresholds and requires both an in-threshold position and a correct visibility prediction.
Predicted tracks are scored in the target camera coordinate frame.
Since OmniX does not predict visibility, we mark all predictions visible.
Scores are computed per input and averaged equally across inputs.

\subsection{Main Results}

\paragraph{Main comparison.}
Table~\ref{tab:main-results} combines tracking quality and end-to-end efficiency on the three TAPVid-3D sources.
On the 48-frame minival evaluations, SCLR maintains both tracking metrics while reducing memory by about half and achieving over $6\times$ speedup.

\paragraph{3D trajectory comparison.}
Figure~\ref{fig:trajectory-comparison} visualizes the reconstructed 3D scene and query trajectories on the DAVIS bear sequence. All models use the same seven locations on the moving bear; within each row, the native and SCLR views share the scene point cloud, camera view, and crop.


Module profiling attributes the gains to the spatiotemporal module (61.3--61.9$\times$), trajectory module (7.4--7.6$\times$), and offset head (6.5$\times$); the backbone and geometry head remain near their original runtime.

\begin{figure}[t]
\centering
\includegraphics[width=\columnwidth]{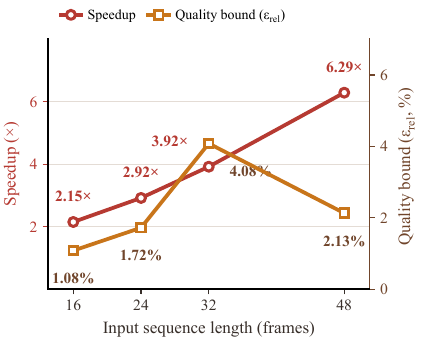}
\caption{DriveTrack input-length profile: speedup uses 64 queries with linear temporal interpolation, while the quality curve reports the paired-bootstrap $\epsilon_{\mathrm{rel}}$ bound on 31 validation clips; 64 frames are omitted because dense OmniX runs out of memory.}
\label{fig:input-length-profile}
\end{figure}

\paragraph{Input-length analysis.}
Table~\ref{tab:input-length} reports the DriveTrack efficiency profile with 64 queries, reaching a $2.15\times$ speedup at 16 frames and a $6.29\times$ speedup at 48 frames; dense OmniX runs out of memory at 64 frames.
Relative to dense OmniX, the DriveTrack input-length analysis on the shared validation subset changes APD$_{3D}$/3D-AJ by $+0.02/+0.03$ percentage points at 24 frames and $-0.33/-0.21$ percentage points at 32 frames.
Figure~\ref{fig:input-length-profile} visualizes the speedup and relative quality-bound trends across the measured sequence lengths.

\begin{table}[t]
\caption{DriveTrack efficiency across input lengths with 64 queries and linear temporal interpolation; latency and memory are reported in separate dense OmniX and SCLR subcolumns.}
\label{tab:input-length}
\centering
\scriptsize
\begin{tabular}{@{}rrrrrr@{}}
\toprule
\textbf{Frames} & \multicolumn{2}{c}{\textbf{Latency (ms)}} & \multicolumn{2}{c}{\textbf{Peak memory (GB)}} & \textbf{Speedup} \\
\cmidrule(lr){2-3}\cmidrule(lr){4-5}
 & \textbf{OmniX} & \textbf{SCLR} & \textbf{OmniX} & \textbf{SCLR} & \\
\midrule
16 & 1,360.0 & 633.9 & 12.83 & 10.49 & $2.15\times$ \\
24 & 2,866.5 & 982.9 & 20.75 & 14.25 & $2.92\times$ \\
32 & 5,261.7 & 1,341.1 & 31.32 & 19.30 & $3.92\times$ \\
48 & 13,490.8 & 2,146.3 & 60.41 & 30.29 & $6.29\times$ \\
64 & OOM & 3,050 & OOM & 45.41 & -- \\
\bottomrule
\end{tabular}
\end{table}

\paragraph{Migration Experiments.}
We transfer temporal-anchor reconstruction and GSR to 4RC and Any4D, adapting the reconstruction to each model's native input and output representation~\citep{luo2026fourc,karhade2025any4d}.
QSE is not added as a separate stage: 4RC already decodes conditional point-time queries, whereas Any4D predicts metric point maps conditioned on a reference view.
CTR's coefficient projection depends on the channel-wise linearity of OmniX's DTSH; for 4RC and Any4D, we instead vary the temporal anchor budget and reconstruct outputs over each model's full sequence.
For both models, the anchor frames are selected deterministically using fixed temporal sampling schedules.
For 4RC, we use its 30-frame inference sequence as the full reconstruction horizon, run the model on 8, 15, or 22 uniformly spaced anchor frames, and reconstruct trajectories at all 30 timestamps.
For 4RC, we estimate the rigid motion between adjacent anchors from corresponding 3D points with robustly reweighted Kabsch~\citep{kabsch1976solution}, then interpolate the poses on SE(3) with constant body velocity~\citep{sola2018microlie}.
Any4D refers to its frame-wise input images as views; for its 24-frame sequence, we retain the designated reference frame and select 7, 11, 15, or 19 additional anchor frames, giving total anchor budgets of 8, 12, 16, or 20.
From each anchor set, we reconstruct 3D point maps at all 24 timestamps on SE(3) and assess quality by mean relative 3D error against the full-input prediction.
Table~\ref{tab:transfer} reports the speedup for each anchor budget and full-sequence reconstruction horizon.

\begin{table}[t]
\caption{Speedup from temporal-anchor reconstruction on DriveTrack. The anchor count varies, while each setting reconstructs the full sequence.}
\label{tab:transfer}
\centering
\scriptsize
\begin{tabular}{@{}lrrr@{}}
\toprule
\textbf{Model} & \shortstack{\textbf{Anchor}\\\textbf{frames}} & \shortstack{\textbf{Full sequence}\\\textbf{(frames)}} & \textbf{Speedup} \\
\midrule
4RC & 8 & 30 & $11.35\times$ \\
4RC & 15 & 30 & $3.72\times$ \\
4RC & 22 & 30 & $1.87\times$ \\
Any4D & 8 & 24 & $2.80\times$ \\
Any4D & 12 & 24 & $1.90\times$ \\
Any4D & 16 & 24 & $1.43\times$ \\
Any4D & 20 & 24 & $1.13\times$ \\
\bottomrule
\end{tabular}
\end{table}

The SE(3) temporal-anchor reconstruction accelerates both models while keeping their predictions close to their full-input outputs.

\subsection{Ablation Study}

We perform leave-one-out ablations of QSE and CTR on the same DriveTrack validation subset, using 48-frame inputs and linear temporal interpolation.
Table~\ref{tab:module-ablation} reports end-to-end latency, peak memory, and the relative quality bound for each configuration.

\begin{table}[t]
\caption{Leave-one-out ablations on DriveTrack with 48-frame inputs and linear temporal interpolation. The quality bound is the largest absolute endpoint of the paired-bootstrap 95\% confidence intervals for relative changes in tracking metrics; lower is better.}
\label{tab:module-ablation}
\centering
\scriptsize
\begin{tabular}{@{}lrrr@{}}
\toprule
\textbf{Configuration} & \textbf{Latency (ms)} & \textbf{Memory (GB)} & \shortstack{\textbf{Quality bound}\\\textbf{(\%)}} \\
\midrule
Full & 2,144.0 & 30.30 & 2.16 \\
w/o QSE & 3,616.9 & 63.42 & 2.16 \\
w/o CTR & 2,556.9 & 27.67 & 4.24 \\
\bottomrule
\end{tabular}
\end{table}

\paragraph{Effect of QSE.}
QSE gathers the queried rows before trajectory readout and scatters the resulting trajectories back into the standard output layout.
Since each row samples the shared trajectory field independently, gathering query rows preserves their dense-readout predictions exactly.
Without QSE, trajectory decoding returns to the full image grid: latency rises from $2{,}144.0$ to $3{,}616.9$~ms and peak memory from $30.30$ to $63.42$~GB, while the reported quality bound remains $2.16\%$.

\paragraph{Effect of CTR.}
At $T=48$ and $M=12$, CTR reduces the temporal value width from $9T+1=433$ to $9M+1=109$ before MSDA.
Because MSDA applies spatial weights independently to each value channel, the projections at selected anchors remain exact; linear interpolation reconstructs the intermediate timestamps.
Removing CTR raises latency from $2{,}144.0$ to $2{,}556.9$~ms and worsens the quality bound from $2.16\%$ to $4.24\%$, an increase of $2.08$ percentage points consistent with the temporal smoothing effect of anchor interpolation.
CTR also uses $2.63$~GB more peak memory than the no-CTR variant in this ablation.

\section{Limitations}

SCLR reconstructs intermediate timestamps from sparse temporal anchors, so its predictions are approximate rather than lossless.
When motion changes sharply and occlusion patterns are complex, sparse anchors may fail to capture rapid trajectory and visibility changes, leading to larger reconstruction errors.

\section{Conclusion}

SCLR is a training-free, plug-and-play framework that accelerates various frozen feed-forward 4D models by reducing redundant computation in dense trajectory fields without changing their pretrained weights.
QSE restricts trajectory decoding to requested pixels and restores the dense output layout while retaining exact queried predictions; CTR exploits the channel-wise linearity of OmniX's Deformable Trajectory Sampling Head to compute exact projections at sparse temporal anchors and reconstruct intermediate timestamps; GSR interpolates anchor poses on SE(3) while preserving each query's reference frame~\citep{jiang2026omnix,sola2018microlie}.
On OmniX, SCLR achieves over a $6\times$ speedup with about half the peak memory across DriveTrack, PStudio, and ADT while maintaining TAPVid-3D tracking quality~\citep{jiang2026omnix,koppula2024tapvid3d}.
The SE(3) temporal-anchor reconstruction also accelerates other feed-forward 4D models under their respective input protocols~\citep{luo2026fourc,karhade2025any4d}.

\section*{AI Use Statement}
AI tools assisted with manuscript drafting and language editing; the authors are responsible for the final content.
\section*{Impact Statement} 
This work aims to lower the computational cost of feed-forward 4D reconstruction and point tracking, enabling their use under tighter runtime and memory constraints.


\bibliography{refs}
\bibliographystyle{icml2027}

\newpage
\appendix
\onecolumn

\section{Supplementary Experiments}

\subsection{OmniX Temporal Anchor Budget}

We vary the number of temporal anchors $M$ while keeping the reconstruction horizon fixed at $T=48$ frames.
The sweep uses a 31-clip DriveTrack validation subset; all settings reconstruct trajectories at all 48 timestamps using linear temporal interpolation.
Let $\mathcal{K}$ be the set of tracking metrics included in the quality summary.
For each metric index $\kappa\in\mathcal{K}$, we use 4,000 paired bootstrap resamples of clips to obtain a 95\% confidence interval $[\ell_\kappa,u_\kappa]$ for its relative change from the dense OmniX reference.
We summarize the largest interval endpoint as $\epsilon_{\mathrm{rel}}=\max_{\kappa\in\mathcal{K}}\max(|\ell_\kappa|,|u_\kappa|)$; lower values indicate closer tracking quality.
Table~\ref{tab:omni-anchor-budget} reports the quality bound, latency, and memory for each anchor budget.

Although $M=10$ has a smaller quality bound on this subset, the six-group comparison favors $M=12$, whose worst-case margin to the 5.85\% quality budget is 1.57 percentage points, compared with 0.55 for $M=10$.
The main experiments therefore use $M=12$, which also has lower measured latency and memory than the larger tested budgets.

\section{Algorithmic Notes}

\subsection{Query Support Aware Exact Computation}

For source frame $j$, let $\mathcal{Q}_j\subseteq\Omega$ be the queried pixels, $\mathbf{T}_j$ the shared sparse trajectory field, and $\mathbf{U}_j(\mathbf{p})$ the DTSH sampling parameters at pixel $\mathbf{p}$, including offsets, weights, and the dynamic score.
Write $\phi(\mathbf{U}_j(\mathbf{p});\mathbf{T}_j)$ for the trajectory readout of one pixel and $\Phi(\mathbf{U}_j;\mathbf{T}_j)$ for the row-wise dense readout.
Let $\Pi_{\mathcal{Q}_j}$ select the rows indexed by $\mathcal{Q}_j$.
Because each output row uses only its own offsets and weights to sample the shared field, selecting query rows before evaluation gives the same queried trajectories as evaluating the dense field first:
\begin{equation}
    \Pi_{\mathcal{Q}_j}\Phi(\mathbf{U}_j;\mathbf{T}_j)
    =
    \Phi(\Pi_{\mathcal{Q}_j}\mathbf{U}_j;\mathbf{T}_j).
\end{equation}
QSE scatters these computed rows into the expected query layout; it leaves the shared image features and trajectory field unchanged while reducing trajectory-readout work from $HW$ pixels to $|\mathcal{Q}_j|$ pixels.

\subsection{Chebyshev Temporal Rank Reduction}

Let $\boldsymbol{\tau}(\mathbf{x})\in\mathbb{R}^{T\times9}$ be the motion coefficients at spatial location $\mathbf{x}$, and let $\mathcal{S}=\{a_m\}_{m=0}^{M-1}$ be an anchor set containing the first and last timestamps.
For piecewise-linear reconstruction, define the largest anchor gap by $h(\mathcal{S})=\max_{0\leq m<M-1}(a_{m+1}-a_m)$.
The $M-1$ gaps sum to $T-1$, so their maximum cannot be smaller than $\lceil(T-1)/(M-1)\rceil$; a balanced integer grid attains this minimum:
\begin{equation}
    a_m=\operatorname{round}\!\left(m\frac{T-1}{M-1}\right),
    \qquad m=0,\ldots,M-1.
\end{equation}
Write $\Delta_m=a_{m+1}-a_m$ and let $L_{\tau}=\max_{\mathbf{x}\in\mathcal{G},\,t\in[0,T-1]}\|\partial_t^2\boldsymbol{\tau}(\mathbf{x},t)\|_2$ for a twice-differentiable temporal extension.
The linear interpolation remainder on interval $m$ is bounded by $L_{\tau}\Delta_m^2/8$, giving a sequence-wide error bound of $L_{\tau}h(\mathcal{S})^2/8$.
The rounded grid therefore minimizes this worst-case interpolation-error bound.

Let $\mathbf{E}\in\mathbb{R}^{M\times T}$ select the anchor rows, so the sampled coefficients are $\mathbf{Y}(\mathbf{x})=\mathbf{E}\boldsymbol{\tau}(\mathbf{x})$.
For $a_m\leq j\leq a_{m+1}$, set $\alpha_j=(j-a_m)/(a_{m+1}-a_m)$ and reconstruct
\begin{equation}
    \widehat{\boldsymbol{\tau}}_j(\mathbf{x})
    =(1-\alpha_j)\mathbf{Y}_m(\mathbf{x})
      +\alpha_j\mathbf{Y}_{m+1}(\mathbf{x}).
\end{equation}
Equivalently, a piecewise-linear interpolation matrix $\mathbf{B}\in\mathbb{R}^{T\times M}$ gives $\widehat{\boldsymbol{\tau}}=\mathbf{B}\mathbf{E}\boldsymbol{\tau}$.

Let $\mathcal{A}_{\mathrm{sp}}$ denote the MSDA spatial sampler with its predicted offsets and weights fixed.
The sampler applies spatial weights independently to each value channel, so temporal selection commutes with spatial sampling channel by channel~\citep{zhu2021deformabledetr}:
\begin{equation}
    \mathcal{A}_{\mathrm{sp}}(\mathbf{E}\boldsymbol{\tau})
    =\mathbf{E}\mathcal{A}_{\mathrm{sp}}(\boldsymbol{\tau}),
    \qquad
    \widehat{\boldsymbol{\tau}}
    =\mathbf{B}\mathbf{E}\mathcal{A}_{\mathrm{sp}}(\boldsymbol{\tau}).
\end{equation}
Thus, anchor projections are exact at selected timestamps, and approximation is introduced only by interpolation between anchors; the value width falls from $9T+1$ to $9M+1$, with the dynamic score retained separately.

Let $k$ be the temporal frequency index and $\eta_k$ the response at that frequency.
With $\operatorname{sinc}(x)=\sin(x)/x$ and $\operatorname{sinc}(0)=1$, uniform anchors induce the following approximate frequency response:
\begin{equation}
    |\eta_k|\approx\operatorname{sinc}^{2}\!\left(\frac{\pi k\bar h}{T}\right),
    \qquad \bar h=\frac{T-1}{M-1},
\end{equation}
This response explains why sparse anchors preserve smooth temporal variation more faithfully than rapid changes.

\begin{table}[t]
\caption{OmniX anchor-budget sweep with a fixed 48-frame reconstruction horizon and linear temporal interpolation. Each anchor budget reconstructs all 48 timestamps; dashes mark unmeasured latency and memory.}
\label{tab:omni-anchor-budget}
\centering
\scriptsize
\begin{tabular}{@{}rrrr@{}}
\toprule
\textbf{Anchors $M$} & \shortstack{\textbf{Quality bound}\\\textbf{$\epsilon_{\mathrm{rel}}$ (\%)}} & \textbf{Latency (ms)} & \textbf{Peak memory (GB)} \\
\midrule
8 & 3.58 & -- & -- \\
10 & 1.50 & 2,096.5 & 29.83 \\
\textbf{12} & \textbf{2.16} & \textbf{2,135.5} & \textbf{30.30} \\
16 & 1.83 & 2,170.7 & 31.23 \\
18 & 3.19 & 2,202.9 & 31.69 \\
20 & 3.77 & 2,229.8 & 32.16 \\
24 & 3.04 & 2,276.7 & 33.09 \\
\bottomrule
\end{tabular}
\end{table}

\subsection{Geometry Preserving SE(3) Temporal Reconstruction}

For query $n$ at timestamp $j$, let $\mathbf{r}_{n,j}\in\mathbb{R}^{6}$ and $\mathbf{b}_{n,j}\in\mathbb{R}^{3}$ denote the rotation and translation components of the 9D motion coefficient.
Following OmniX, we decode the 6D rotation by Gram--Schmidt orthogonalization~\citep{jiang2026omnix}.
Writing $\mathbf{r}_{n,j}=[\mathbf{r}_1^\top,\mathbf{r}_2^\top]^\top$, the orthonormal columns and rotation matrix are
\begin{equation}
    \mathbf{u}_1=\frac{\mathbf{r}_1}{\|\mathbf{r}_1\|},\quad
    \mathbf{v}_2=\mathbf{r}_2-(\mathbf{u}_1^\top\mathbf{r}_2)\mathbf{u}_1,\quad
    \mathbf{u}_2=\frac{\mathbf{v}_2}{\|\mathbf{v}_2\|},\quad
    \mathbf{A}_{n,j}=[\mathbf{u}_1,\mathbf{u}_2,\mathbf{u}_1\times\mathbf{u}_2]\in\mathrm{SO}(3).
\end{equation}
The rigid pose is $\mathbf{G}_{n,j}=\begin{bmatrix}\mathbf{A}_{n,j}&\mathbf{b}_{n,j}\\\mathbf{0}^\top&1\end{bmatrix}\in\mathrm{SE}(3)$.

For neighboring anchor poses, define $\Delta\mathbf{G}_{n,m}=\mathbf{G}_{n,a_m}^{-1}\mathbf{G}_{n,a_{m+1}}$ and its Lie-algebra coordinate $\boldsymbol{\Xi}_{n,m}=\log(\Delta\mathbf{G}_{n,m})$.
The constant-body-twist interpolation is $\widehat{\mathbf{G}}_{n,j}=\mathbf{G}_{n,a_m}\exp(\alpha_j\boldsymbol{\Xi}_{n,m})$ for $a_m\leq j\leq a_{m+1}$~\citep{sola2018microlie}.

For $\boldsymbol{\Xi}=(\boldsymbol{\omega},\mathbf{v})\in\mathfrak{se}(3)$, let $\varphi=\|\boldsymbol{\omega}\|$ and $\mathbf{W}=[\boldsymbol{\omega}]_\times$, where $[\boldsymbol{\omega}]_\times\mathbf{x}=\boldsymbol{\omega}\times\mathbf{x}$.
The exponential map converts the scaled twist into a valid rigid transform, with the translational component given by the left Jacobian $\mathbf{J}$:
\begin{equation}
    \exp\!\begin{pmatrix}\mathbf{W}&\mathbf{v}\\\mathbf{0}^\top&0\end{pmatrix}
    =
    \begin{pmatrix}\exp(\mathbf{W})&\mathbf{J}(\boldsymbol{\omega})\mathbf{v}\\\mathbf{0}^\top&1\end{pmatrix},
    \quad
    \mathbf{J}=\mathbf{I}+\frac{1-\cos\varphi}{\varphi^2}\mathbf{W}
    +\frac{\varphi-\sin\varphi}{\varphi^3}\mathbf{W}^2.
\end{equation}
Here $\mathbf{I}$ is the $3\times3$ identity matrix.
For a relative pose with rotation $\mathbf{R}$ and translation $\mathbf{b}$, the logarithm returns the rotation vector $\boldsymbol{\omega}=\operatorname{Log}_{\mathrm{SO}(3)}(\mathbf{R})$ and translation coordinate $\mathbf{v}=\mathbf{J}^{-1}\mathbf{b}$, with
\begin{equation}
    \mathbf{J}^{-1}=\mathbf{I}-\tfrac12\mathbf{W}
    +\frac{1-\frac{\varphi}{2}\cot(\varphi/2)}{\varphi^2}\mathbf{W}^2.
\end{equation}
The exponential and logarithm keep interpolated rotations on $\mathrm{SO}(3)$ and make the motion linear in body-twist coordinates; near zero rotation, their Jacobians use the corresponding Taylor limits for numerical stability.

For a query whose source timestamp is $j_n$, GSR normalizes the interpolated pose by the pose evaluated at that source timestamp:
\begin{equation}
    \overline{\mathbf{A}}_{n,j}=\mathbf{A}_{n,j}\mathbf{A}_{n,j_n}^{\top},
    \qquad
    \overline{\mathbf{b}}_{n,j}=\mathbf{b}_{n,j}-\mathbf{b}_{n,j_n}.
\end{equation}
At $j=j_n$, this gives $\overline{\mathbf{A}}_{n,j_n}=\mathbf{I}$ and $\overline{\mathbf{b}}_{n,j_n}=\mathbf{0}$, so the source point is recovered exactly under OmniX's native dynamic gate.

\paragraph{Kabsch alignment for 4RC.}
4RC exposes 3D point predictions rather than explicit rigid poses, so we estimate each inter-anchor pose from corresponding 3D points before applying the same $\mathrm{SE}(3)$ interpolation.
Given $N_{\mathrm{corr}}$ corresponding points $\{\mathbf{x}_i,\mathbf{y}_i\}_{i=1}^{N_{\mathrm{corr}}}$ and nonnegative robust weights $w_i$, weighted Kabsch solves
\begin{equation}
    (\widehat{\mathbf{R}},\widehat{\mathbf{b}})
    =\arg\min_{\mathbf{R}\in\mathrm{SO}(3),\,\mathbf{b}\in\mathbb{R}^3}
    \sum_{i=1}^{N_{\mathrm{corr}}}w_i\|\mathbf{R}\mathbf{x}_i+\mathbf{b}-\mathbf{y}_i\|_2^2.
\end{equation}
Define the weighted centroids $\bar{\mathbf{x}}=(\sum_{i=1}^{N_{\mathrm{corr}}}w_i\mathbf{x}_i)/(\sum_{i=1}^{N_{\mathrm{corr}}}w_i)$ and $\bar{\mathbf{y}}=(\sum_{i=1}^{N_{\mathrm{corr}}}w_i\mathbf{y}_i)/(\sum_{i=1}^{N_{\mathrm{corr}}}w_i)$.
After centering the weighted point sets, let $\mathbf{C}=\sum_{i=1}^{N_{\mathrm{corr}}}w_i(\mathbf{x}_i-\bar{\mathbf{x}})(\mathbf{y}_i-\bar{\mathbf{y}})^\top=\mathbf{U}_{\mathrm{svd}}\mathbf{\Sigma}_{\mathrm{svd}}\mathbf{V}_{\mathrm{svd}}^\top$ be the singular value decomposition.
The fitted transform is $\widehat{\mathbf{R}}=\mathbf{V}_{\mathrm{svd}}\operatorname{diag}(1,1,\det(\mathbf{V}_{\mathrm{svd}}\mathbf{U}_{\mathrm{svd}}^\top))\mathbf{U}_{\mathrm{svd}}^\top$ and $\widehat{\mathbf{b}}=\bar{\mathbf{y}}-\widehat{\mathbf{R}}\bar{\mathbf{x}}$~\citep{kabsch1976solution}.
The robust weights reduce the influence of outlying correspondences, and the resulting pose supplies an anchor transform for the interpolation above.

\end{document}